\documentclass[sigconf,nonacm]{acmart}

\setcopyright{none}
\renewcommand\footnotetextcopyrightpermission[1]{}
\usepackage{xspace}
\usepackage{booktabs}
\usepackage{overpic}
\usepackage[breakable]{tcolorbox}
\usepackage{enumitem}
\setlist{nosep, leftmargin=*}
\usepackage[labelfont=bf,textfont=md,skip=3pt,font=footnotesize]{caption}

\newcommand{\caplead}[1]{\textbf{#1}}
\newcommand{\panellabel}[1]{\makebox(0,0)[bl]{\fontencoding{T1}\fontfamily{phv}\fontseries{b}\fontshape{n}\small\selectfont #1}}
\newcommand{\header}[1]{\vskip 0.06cm \noindent{\bf #1}}
\newtcolorbox{promptblock}{breakable,colback=black!3,colframe=black!35,boxrule=0.3pt,arc=1pt,left=3pt,right=3pt,top=2pt,bottom=2pt,before skip=3pt,after skip=3pt,before upper=\small\sloppy\setlength{\parindent}{0pt}\setlength{\parskip}{2pt}}

\AtEndEnvironment{figure}{\vspace{-8pt}}
\AtEndEnvironment{figure*}{\vspace{-8pt}}

\makeatletter
\patchcmd{\@startsection}
  {\@tempskipa #4\relax}
  {\@tempskipa #4\relax
   \ifnum#2=1\relax\advance\@tempskipa by 4pt\relax\fi
   \ifnum#2=2\relax\advance\@tempskipa by 4pt\relax\fi}
  {}{\PackageError{paperlayout}{Could not adjust heading spacing}{Check the sectioning definition.}}
\makeatother

\newcommand{\name}{\texttt{Peacodec}\xspace}

\begin{document}

\title{\name{}: Automatic Compressor Discovery with AI}

\author{Dongyin Hu \quad Mingmin Zhao}
\affiliation{\institution{University of Pennsylvania}\country{}}

\begin{abstract}
Scalable learning for AI and sensing poses new challenges for efficient storage and transfer that existing approaches fail to fully address.
We present \name{}, an open-source tool with which AI agents automatically discover compressors.
Provided with representative data from a target modality, a rate--fidelity specification, and a time budget, \name{} guides an agent to discover an expert-level compressor.
The Multi-Session Recursive Self-Improvement (MS-RSI) workflow enables efficient accumulation of knowledge without ever-growing input context.
Our evaluation spanning nine datasets, five rate--fidelity specifications, and four agents shows that \name{}'s best compressors outperform the strongest baseline on every task, in 3~h runs costing $\sim$\$10 each.
They reduce NMSE by $6.5$--$27.9$~dB on sensing data and bitrate by $13.5$--$75.8\%$ on scientific data, and surpass expert-designed media codecs such as JPEG~XL and the Opus Audio Codec.
We envision \name{} helping researchers with future dataset exchange at scale, compressor design, and agent benchmarking.
The code and website are at \href{https://peacodec-site.pages.dev/}{\textcolor{ACMDarkBlue}{peacodec-site.pages.dev}}.
 \end{abstract}

\maketitle
\pagestyle{plain}   

\vspace{-8pt}
\section{Introduction}
\label{sec:intro}

\begin{figure}[t]
\centering
\includegraphics[width=\columnwidth]{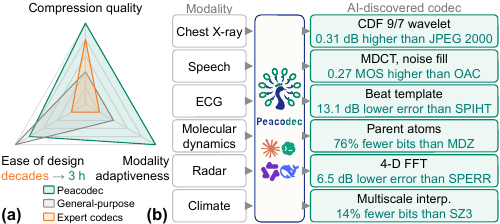}
\caption{\caplead{Compressor design today and with \name{}.} (a) Expert codecs take up to decades per modality, while general-purpose ones do not fully exploit the data's structure, limiting quality. (b) \name{} enables AI agents to discover a better-than-expert compressor for each modality in a 3\,h run at $\sim$\$10.} 
\label{fig:teaser}
\vspace{-5pt}
\end{figure}

The pursuit of general intelligence relies on learning from increasingly large and diverse data collections~\cite{hoffmann2022chinchilla}.
Large language models train on trillions of tokens~\cite{yang2025qwen3}, while video and audio models learn from over a million hours of recordings~\cite{assran2025vjepa2,sekoyan2025canary1bv2}.
This paradigm now extends to wireless, wearable, and ambient sensing~\cite{narayanswamy2025lsm,zhu2026ambientfm,xu2026opensla}, as well as geophysical data and materials simulations~\cite{bodnar2025aurora,barrosoluque2024omat24}.
Storing, transmitting, and repeatedly loading datasets for training at this scale create a growing systems bottleneck.

Mainstream media modalities benefit from decades of research in optimized, standardized codecs~\cite{wallace1991jpeg,wiegand2003h264}.
In contrast, emerging sensing and scientific datasets lack a comparable ecosystem.
Practitioners consequently fall back on general-purpose numerical compressors~\cite{lindstrom2014zfp,liang2023sz3,li2023sperr}, which are valuable yet leave modality-specific data structure unexploited.
A compression framework for these datasets should satisfy three core properties:

\noindent\textbf{P1. Modality-adaptive quality:}
It should discover and exploit the underlying structure of diverse data modalities without substantial manual engineering.

\noindent\textbf{P2. Configurable rate--fidelity specifications:}
It should support lossless compression, bitrate minimization under an error bound, and quality optimization within a byte budget.

\noindent\textbf{P3. Lightweight execution:}
The resulting codecs should run efficiently on standard hardware for training and storage pipelines with valid reconstruction.

Recent coding and scientific agents have demonstrated algorithm discovery and systems optimization through automated experimentation~\cite{novikov2025alphaevolve,cheng2025adrs}.
These capabilities suggest that agents could identify generative regularities in unfamiliar data and translate them into specialized codecs, as human experts do.
Motivated by the longstanding link between compression and intelligence, we ask: \emph{can AI agents discover competitive compressors across modalities?}

We propose \name{} (Fig.~\ref{fig:teaser}), an open-source tool and, to our knowledge, the first compression framework that meets all three properties. 
By formulating compressor discovery as a constrained optimization problem over executable codec programs, \name{} guides AI agents to discover specialized compressors for datasets that lack an expert compression ecosystem.
Given representative data, a data description, and a rate--fidelity specification, \name{} guides iterative agent search for programs that optimize compression quality while satisfying user constraints.
Its modular design aims to support diverse modalities and rate--fidelity specifications for researchers from all domains.

Realizing \name{} requires addressing two key challenges.

First, a data description rarely reveals which signal structures a codec can exploit.
Knowing that data come from a molecular-dynamics simulation hints at structures, but not at which ones pay off.
\name{} therefore introduces \emph{Multi-Session Recursive Self-Improvement} (MS-RSI), a workflow in which agents improve their domain understanding and codec quality through recursive experiment sessions.
In each session, a fresh agent selects a prior codec to branch from and explores a targeted hypothesis before committing a candidate codec.
The agent hands over a structured report of findings, failed ideas, and next steps to later sessions, rather than a single ever-growing context. 
MS-RSI therefore lets agents accumulate explicit domain knowledge across sessions while keeping each session's working context clean and bounded.

Second, optimizing a numerical metric over unrestricted code risks metric hacking and overfitting.
\name{} mitigates this risk through controlled execution and independent evaluation.
The task environment restricts the agent to representative development data and enforces a strict development--test split, with final codecs evaluated on unseen data to guard against overfitting.
An independent evaluator checks reconstruction fidelity and resource limits, and requires the compressed bitstream to contain all recording-specific decoding information to prevent metric hacking.

We evaluate \name{} across nine datasets spanning sensing, scientific, and media data, with five rate--fidelity specifications and four proprietary and open-weight agents.
Compared with existing compressors, \name{} reduces NMSE by $6.5\text{--}27.9$~dB at the same byte budgets on sensing data and uses $13.5\text{--}75.8\%$ fewer bits under the same error bounds on scientific data, even against specially designed baselines.
Even on media data, where expert-designed codecs dominate, \name{} uses $3.1\%$ fewer bits on lossless chest X-rays and reaches $0.31$~dB higher PSNR on lossy ones and $0.27$ higher MOS on speech.
MS-RSI uses $2.3\text{--}4.2\times$ less input context per model call than a single session at comparable codec quality.

We envision \name{} as a helpful toolkit and infrastructure for researchers to store and exchange future releases of datasets economically and at scale with discovered compressors. 
Researchers can also build on the discovered codecs and reports for new perspectives on their data, and \name{} can serve as a benchmark of AI agents' physical understanding of real signals.

Our contributions are as follows:
\begin{itemize}
    \item We introduce and \href{https://peacodec-site.pages.dev/}{\textcolor{ACMDarkBlue}{release}} \name{}, an open-source harness for automatic compressor discovery with AI that supports future dataset exchange, compressor design, and agent benchmarking.
    \item We propose MS-RSI, a multi-session experimental workflow that accumulates knowledge across fresh sessions, rather than one growing conversation, with less context per model call.
    \item We evaluate \name{} across diverse data and rate--fidelity specifications to show that its codecs outperform existing ones.
\end{itemize}
 \section{\name{} Design}
\label{sec:design}

\begin{figure}[t]
\centering
\includegraphics[width=\columnwidth]{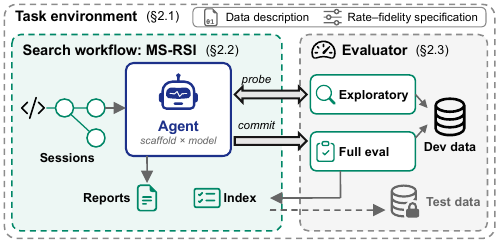}
\caption{\caplead{System overview.}
\name{} orchestrates MS-RSI sessions and manages controlled execution and evaluation.}
\vspace{-8pt}

\label{fig:system}
\end{figure}

This section presents the architecture and problem formulation of \name{} (\S\ref{sec:design-overview}), the MS-RSI workflow that manages long-horizon discovery across fresh sessions (\S\ref{sec:design-msrsi}), and the execution and evaluation safeguards that prevent overfitting and metric hacking (\S\ref{sec:design-harness}).

\subsection{Overview and Problem Formulation}
\label{sec:design-overview}

\noindent\textbf{Compressor discovery as constrained program optimization.}
We formulate compressor discovery as an optimization problem over executable encoder--decoder programs.
A \emph{compression task} pairs a dataset $\mathcal{D}$ with a \emph{rate--fidelity specification}: what to optimize (the task score $S$) and what bound to satisfy (the constraint $c$).
For each recording $x \in \mathcal{D}$, the encoder $b = E(x, m)$ maps the signal and recording-invariant format metadata $m$ to a self-contained bitstream $b$, and the decoder $\hat{x} = D(b, m)$ reconstructs the signal from that bitstream.
The agent solves the following problem:
\vspace{-3pt}
\begin{equation}
\label{eq:codec-optimization}
\begin{aligned}
    \min_{E,D} \quad & S(E,D) \\
    \text{s.t.} \quad
        & c(E,D;x) \le c_{\max}(x),\quad \forall x \in \mathcal{D}, \\
        & T(E,D) \ge T_{\min}.
\end{aligned}
\end{equation}

\vspace{-3pt}
The specification is defined in one of two ways, with lower scores always indicating better performance:
\begin{enumerate}
    \item \textbf{Rate minimization:} $S$ is bitrate, $c$ measures reconstruction error, and $c_{\max}(x)$ is the fidelity bound, such as 0 for lossless recovery or a prescribed bound on point-wise maximum error.
    \item \textbf{Quality optimization:} $S$ measures reconstruction distortion using metrics such as normalized mean squared error (NMSE) or negated peak signal-to-noise ratio (PSNR). Here $c$ is bitstream size and $c_{\max}(x)$ is the per-recording byte budget.
\end{enumerate}

The throughput $T$ is the total input size divided by the cumulative single-threaded encoding and decoding wall-clock time across $\mathcal{D}$.
When a specification includes multiple operating points (rates or error bounds), $S$ is the weighted mean of their scores and the constraints apply separately at each point (\S\ref{sec:setup}).

\noindent\textbf{A reusable harness for compressor discovery.}
Domains differ in data formats and rate--fidelity specifications, requiring a flexible, reusable harness that accommodates diverse tasks and agent implementations.
\name{} addresses this need through a modular design with three components (Fig.~\ref{fig:system}):
\begin{enumerate}
    \item \textbf{Task environment:} Provides dataset access, data descriptions, the rate--fidelity specification, starting codecs, and the evaluation safeguards.
    \item \textbf{Search workflow:} Organizes data exploration and manages agent context and candidate codec decisions.
    \item \textbf{Agent:} The combination of a command-line agent \emph{scaffold} and a backend \emph{language model} that conducts experiments and implements encoder--decoder programs.
\end{enumerate}
This design enables new compression tasks to reuse existing workflows and agents, while letting users adopt alternative search workflows or agent backends independently.

\subsection{Multi-Session Recursive Self-Improvement}
\label{sec:design-msrsi}

Discovering a competitive codec for an unfamiliar modality requires learning which properties of the data can be exploited for compression.
MS-RSI organizes this learning into focused experiments across fresh agent sessions, carrying forward executable codecs, verified evaluation scores, and experimental reports.

\noindent\textbf{Hypothesis-driven probing.}
A data description provides helpful context, but it does not reveal the detailed statistical structure that can be exploited for compression.
The agent must experiment on the data to identify useful compression opportunities.
Yet implementing and fully evaluating a codec for every hypothesis is computationally expensive and conflates signal discovery with code debugging.
The harness therefore gives the agent two interfaces that separate \emph{exploratory probing} from \emph{committed codec evaluation}.
The exploratory interface supports lightweight diagnostics and fast, uncommitted partial evaluations on selected data subsets.
The agent uses this interface to test hypotheses before committing to a complete implementation.
When empirical probing supports a hypothesis, the agent commits the candidate implementation and submits it through the full-evaluation interface, which evaluates a snapshot of the committed code and archives that copy with its scores.
Across tasks, partial evaluations provide feedback a median of $15.8\times$ faster than full evaluations.

\noindent\textbf{Fresh sessions and branching.}
Probing involves frequent data inspection, code editing, and evaluation, with a median of 0.76 diagnostic and evaluation commands per active minute across all four agents.
When these interactions and their outputs remain in one long conversation, the history quickly accumulates and later model calls must process increasing amounts of context.
MS-RSI addresses this growth by dividing a discovery run into a sequence of fresh agent \emph{sessions}, each with a clean context window and its own git branch.
The run begins by evaluating a naive codec implementation as the starting point.
Each session then branches from a committed codec to further investigate a follow-up hypothesis.
An agent can choose to start at the best codec so far, or select an earlier evaluated commit to pursue an alternative codec.
These branches form a tree whose nodes are sessions (\S\ref{sec:results-built}), preserving earlier implementations for further investigation while keeping conversation history constrained to each session.

\noindent\textbf{Cross-session handoffs.}
Starting each session with a clean context leaves behind the conversation explaining earlier codec changes.
Without it, later sessions may repeat unsuccessful experiments or spend time rediscovering data properties already measured.
MS-RSI therefore has each session write a report describing the hypothesis tested, observed data properties, unsuccessful approaches, and suggested next steps.
Each observation identifies the data subset measured and whether the evidence comes from an exploratory probe or a full evaluation, allowing later sessions to audit the claim.
However, reports may also contain mistaken scores or interpretations~\cite{lu2024aiscientist}.
The harness therefore records \emph{facts} it independently verifies, including which committed codec was evaluated and its measured score, in a read-only index derived from the immutable evaluation archive.
Agent-reported observations and explanations are \emph{claims}.
Later sessions use the index as the source of scores and are instructed to verify report claims against their cited measurements or by repeating a diagnostic before relying on them.

\subsection{Controlled Execution and Verification}
\label{sec:design-harness}

Optimizing a numerical metric over executable codec programs risks overfitting to the data used during search or exploiting paths that bypass compression.
\name{} addresses these risks through held-out testing and static and runtime isolation.

\noindent\textbf{Development--test separation.}
Selecting codec changes repeatedly on the same recordings can overfit the codec to those recordings.
The harness therefore separates development (dev) data $\mathcal{D}_{\text{dev}}$, used for probing, tuning, and codec selection, from held-out test data $\mathcal{D}_{\text{test}}$.
The agent accesses $\mathcal{D}_{\text{dev}}$ through read-only mounts; $\mathcal{D}_{\text{test}}$ is never present in its discovery run.
After the time budget expires, the harness selects the best valid archived codec on $\mathcal{D}_{\text{dev}}$ and evaluates it once on $\mathcal{D}_{\text{test}}$ outside the agent's search process to identify its true generalization performance.

\noindent\textbf{Self-contained reconstruction.}
Because compression efficiency is measured strictly by the size of the returned bitstream, a codec could inflate its score if the decoder accessed the original recording or out-of-band state left by the encoder.
Reconstruction must therefore depend solely on the compressed bitstream and recording-invariant format metadata.
The evaluator enforces this contract both statically and at runtime.
Before execution, a static scan restricts imports to approved numerical and entropy-coding modules while blocking file I/O, process creation, network access, and runtime introspection that could recover those operations indirectly.
During evaluation, encoding and decoding for each recording run in separate, freshly spawned single-threaded processes confined to private writable storage and isolated Linux mount, network, and PID namespaces.
Once the encoder writes the bitstream and exits, the harness deletes the directory holding the raw input and masks the benchmark dataset before launching the decoder.
Because no files or helper processes can persist across the two stages, any recording-specific side information—such as quantization scales, array shapes, or predictor coefficients—must be serialized into the bitstream itself and counts toward its measured size. \begin{table}[t]
  \centering
  \caption{\caplead{Datasets and specifications.} Dev and test sizes in millions of values; cint: complex integer; MOS: mean opinion score.}
  \label{tab:datasets}
  \footnotesize
  \setlength{\tabcolsep}{2pt}
  \begin{tabular}{@{}lllrrl@{}}
    \toprule
    Task & Source & Spec. & Dev & Test & Data type \\
    \midrule
    \multicolumn{6}{@{}l}{\textit{Sensing}} \\
    FMCW radar, human motion & Hu et al.~\cite{hu2027rf} & NMSE & 164 & 1,885 & cint16 \\
    FMCW radar, vital signs & Yoo et al.~\cite{yoo2021child} & NMSE & 148 & 1,081 & cint16 \\
    Wi-Fi CSI & OPERAnet~\cite{bocus2022operanet} & NMSE & 147 & 1,179 & cint8 \\
    ECG, 12-lead & PTB-XL~\cite{wagner2020ptbxl} & NMSE & 150 & 1,158 & int16 \\
    \midrule
    \multicolumn{6}{@{}l}{\textit{Scientific}} \\
    Climate simulation & CESM-ATM~\cite{zhao2020sdrbench} & Max error & 156 & 279 & float32 \\
    Molecular dynamics & EXAALT~\cite{zhao2020sdrbench} & Max error & 149 & 599 & float32 \\
    X-ray laser detector & EXAFEL~\cite{zhao2020sdrbench} & Max error & 149 & 1,165 & float32 \\
    \midrule
    \multicolumn{6}{@{}l}{\textit{Media}} \\
    Chest X-ray & ChestX-ray14~\cite{wang2017chestxray} & Lossless & 162 & 1,049 & uint8 \\
    Chest X-ray & ChestX-ray14~\cite{wang2017chestxray} & PSNR & 162 & 1,049 & uint8 \\
    Speech, 16\,kHz & LibriSpeech~\cite{panayotov2015librispeech} & MOS & 101 & 311 & int16 \\
    \bottomrule
  \end{tabular}
  \par\vspace{-8pt}
\end{table}

\section{Evaluation}
\label{sec:evaluation}

\begin{figure*}[t]
\centering
\includegraphics[width=\textwidth]{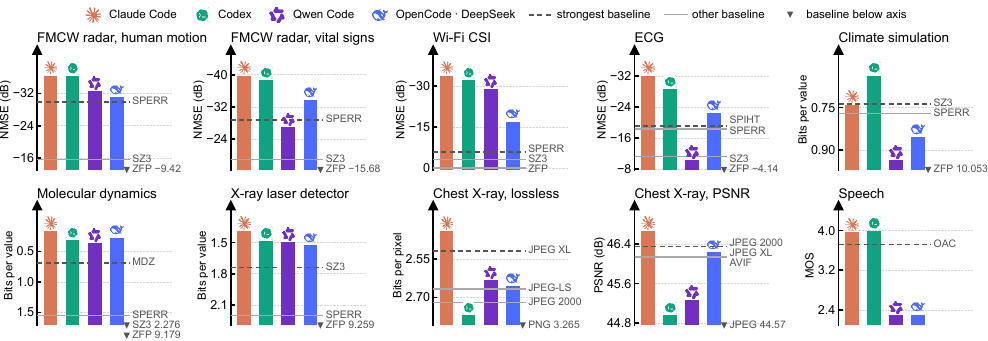}
\caption{\caplead{Compression performance on held-out test data.} Better is up; NMSE and bit axes are negated. OAC: Opus Audio Codec.}
\label{fig:test-results}
\end{figure*}

\label{sec:setup}

\header{Data and specifications.}
We evaluate ten tasks on nine datasets (Tab.~\ref{tab:datasets}) that cover three major categories: four datasets from different sensing modalities, three scientific datasets from SDRBench~\cite{zhao2020sdrbench}, and two media datasets (chest X-rays and speech).
Test splits hold out natural dataset units, such as rooms, subjects, or recordings (Appendix~\ref{app:specs}); both chest X-ray tasks share images and splits.

With $x$ and $\hat{x}$ denoting original and reconstructed data, each task uses its field's conventional metric for evaluation as follows:
\begin{itemize}
  \item \textbf{Sensing:} Normalized mean squared error (NMSE) defined as $10\log_{10}(\|\hat{x}-x\|_2^2/\|x\|_2^2)$ in dB, at compression ratios 4, 8, 16, and 32$\times$ relative to native storage; ECG uses 16, 32, 64, and 128$\times$.\footnote{At $4\times$ and $8\times$ compression, ECG can already be reconstructed losslessly; zero reconstruction error corresponds to $-\infty$ dB under the NMSE definition.}
  \item \textbf{Scientific:} Bits per value subject to $\|\hat{x}-x\|_{\infty}\leq r(\max x-\min x)$ per recording, using relative error bounds $r=10^{-2},10^{-3},10^{-4}$ as in SDRBench~\cite{zhao2020sdrbench}.
  \item \textbf{Images:} The lossless task uses bits per pixel (bpp). The lossy task uses mean per-image peak signal-to-noise ratio (PSNR) at 0.25, 0.5, and 1 bpp; each image's PSNR is $10\log_{10}(255^2/\mathrm{MSE})$ in dB, where MSE is the mean squared pixel error.
  \item \textbf{Speech:} Mean opinion score (MOS) rates speech quality from 1 (bad) to 5 (excellent). We report mean per-utterance MOS predicted by ViSQOL in speech mode~\cite{chinen2020visqol} at 6, 12, and 24 kbps.
\end{itemize}
Reported rates count the full compressed bitstream, including headers and recording-specific metadata such as quantization scales and predictor coefficients.
Following Bj{\o}ntegaard-style curve averaging~\cite{bjontegaard2001}, we summarize each lossy task with a weighted mean of its scores at the tested rates or error bounds.
PSNR and MOS are negated to form a minimization objective.

At each operating point, we use a default minimum throughput of $T_{\min}=500{,}000$ scalar components/s on dev (\S\ref{sec:design-overview}), counting encoding and decoding time together on one core.
Appendix~\ref{app:specs} gives exact scoring conventions and splits.

\header{Baselines.}
For sensing and scientific tasks, we compare against SZ3, ZFP, and SPERR~\cite{liang2023sz3,lindstrom2014zfp,li2023sperr}.
The lossless image baselines are PNG, JPEG-LS, JPEG 2000, and JPEG XL~\cite{boutell1997png,weinberger2000locoi,skodras2001jpeg2000,alakuijala2019jpegxl}.
For lossy images, we use JPEG, JPEG 2000, JPEG XL, and AVIF~\cite{wallace1991jpeg,aom2025avif}, while the Opus Audio Codec (OAC) serves as the speech baseline~\cite{valin2012opus}.
We also include two domain-specific baselines: MDZ for molecular dynamics~\cite{zhao2022mdz} and wavelet--SPIHT for ECG~\cite{compressionkit,lu2000spiht}.
Baselines use documented settings (Appendix~\ref{app:baselines}) and the same rate--fidelity specifications as agent codecs.
To guarantee the maximum-error bound for SZ3, ZFP, and SPERR, we store the positions and exact original values of any samples whose initial reconstruction violates it, allowing the decoder to restore them exactly.
These extra bytes and the time to find and apply corrections count toward compressed size and runtime.

\header{Agents and runs.}
We compare Claude Code with Claude Opus~5.5 and Codex CLI with GPT-6.1 Sol (both high effort), Qwen Code with Qwen3.8-2.4T-A95B, and OpenCode with DeepSeek V4 Pro (both default effort).
Appendix~\ref{app:agents} gives the full settings.
Every agent runs MS-RSI on all ten tasks.
Each condition has one run with 3 h of active agent time and no limit on full dev evaluations.
All runs use an Intel Core i7-13700F workstation with 64 GB RAM; each run is allocated four performance cores and a 24 GB memory cap (Appendix~\ref{app:agents-runs}).

\header{Comparison controls.}
To test whether agents can discover compression structure from the data, we withhold dataset names, file provenance, baseline results, and dataset-specific codec suggestions.
Agents receive neutral descriptions of signal and sample types, tensor layout and dimensions, and sampling rates.
For media tasks, the prompt also encourages inspection of recording-specific structure (Appendix~\ref{app:nudge}).
External network access, scaffold web-search tools, and cross-run memory tools are disabled; a host-side relay permits only model API traffic.
In practical deployments, users can provide dataset names, provenance, and baseline results as additional guidance that may improve compression performance.

\subsection{Compression Performance}
\label{sec:results-main}

\header{Baseline comparison.}
\name{} outperforms the strongest evaluated baseline on each of the ten tasks (Fig.~\ref{fig:test-results}).
The best MS-RSI codecs reduce sensing NMSE by 6.54--27.88 dB relative to SPERR at the same byte budgets, and use 13.5\% and 20.2\% fewer bits than SZ3 on climate simulation and X-ray laser detector data, respectively.
The wins also extend to established media codecs: Claude Code compresses lossless chest X-rays to 2.439 bpp against JPEG XL's 2.518, a 3.1\% saving.
For lossy images, it reaches 46.66 dB PSNR against JPEG 2000's 46.35 dB.
On speech, Codex reaches 3.990 MOS against 3.716 for the Opus Audio Codec (OAC).

MS-RSI codecs also outperform those designed specifically for individual domains.
On molecular dynamics, all four agents beat MDZ, using 0.166--0.363 bits per value (bpv) against its 0.688; the best codec reduces rate by 75.8\%.
On ECG, Claude Code reaches $-32.12$ dB NMSE against wavelet--SPIHT's $-19.03$ dB, a 13.09 dB improvement at the same byte budgets.
The evaluated SPIHT implementation also falls below the minimum throughput at every ratio.
These gains suggest that adapting a codec to a particular data source can improve on designs already specialized for its domain.
Section~\ref{sec:results-built} examines the data properties that the agents exploit.

\begin{figure}[t]
\centering
\includegraphics[width=\columnwidth]{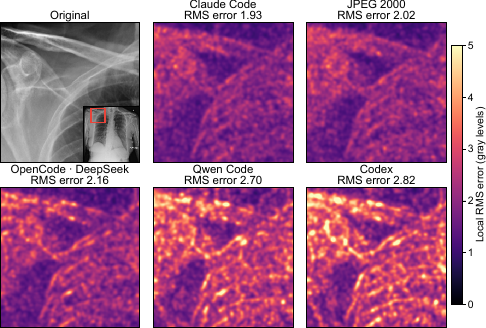}
\caption{\caplead{Decoding error on a chest radiograph.} Local RMS error at 0.25\,bpp on a selected shoulder crop. Bright regions indicate higher reconstruction error.}
\label{fig:qualitative}
\end{figure}

Fig.~\ref{fig:qualitative} illustrates the image comparison at 0.25 bpp.
In a selected shoulder crop, Claude Code's root mean square (RMS) reconstruction error is 1.93 gray levels, compared with 2.02 for JPEG 2000.

\header{Comparison across agents.}
\label{sec:results-agents}
Against each task's strongest baseline, Claude Code wins on 90\% of tasks, Codex on 80\%, OpenCode with DeepSeek on 60\%, and Qwen Code on 40\%.
Their mean within-task ranks are 1.2, 2.3, 3.1, and 3.4, respectively.
Claude Code's overall lead reflects performance across the task suite: it places first or second on every task.
Codex leads on climate simulation and speech.
Even with the same harness, workflow, and time budget, codec quality depends strongly on the agent.

The open-weight agents also achieve substantial gains over established codecs: Qwen Code improves Wi-Fi CSI NMSE by 23.02 dB over SPERR, and OpenCode with DeepSeek uses 60.2\% fewer bits than MDZ on molecular dynamics.

\subsection{Resources, Costs, and Deployment}
\label{sec:results-resources}
\label{sec:results-context}

Compressor discovery consumes agent time and tokens; the resulting programs determine the cost of execution and distribution.

\begin{figure}[t]
\centering
\begin{overpic}[width=\columnwidth,percent]{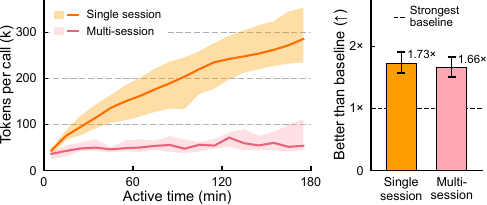}
  \put(1,0.8){\panellabel{(a)}}
  \put(69,0.8){\panellabel{(b)}}
\end{overpic}
\caption{\caplead{Single- and multi-session RSI.} (a) Median input tokens per call; bands: range. (b) Test score relative to the strongest baseline; whiskers: within-pair std.}
\label{fig:context}
\end{figure}

\header{Context efficiency and codec quality.}
We compare MS-RSI with a single-session run using Claude Code and Codex on human-motion radar, climate simulation, and lossless chest X-ray tasks under the 3~h time budget.
MS-RSI cuts mean input tokens per model call by $2.3$--$4.2\times$ across the six pairs, as Fig.~\ref{fig:context}(a) shows.
Single-session median input grows from 43k to 286k tokens per call over the 3~h run, whereas MS-RSI ends at 54k.
To compare quality across tasks, Fig.~\ref{fig:context}(b) shows the geometric mean improvement over each task's strongest baseline in bitrate or linear NMSE~\cite{fleming1986benchmark} (Appendix~\ref{app:context}).
Single-session and MS-RSI runs reach $1.73\times$ and $1.66\times$ gains, respectively, a 4\% difference at far less context.

Total input tokens depend on per-call context and call count (Appendix~\ref{app:context}).
MS-RSI reduces Claude Code's total input tokens by 30--68\% across the three tasks and lowers recorded cost by $\sim$13\% on climate and chest X-rays.
It also cuts Codex's input tokens by 55\% on chest X-rays.
On human-motion radar and climate, however, Codex uses more total input under MS-RSI by making $\sim 3$--$4\times$ as many model calls as its single-session run, which scripted bulk parameter sweeps in a single turn. This pattern is worth investigating.

\header{Discovery and deployment overhead.}
Across the ten tasks, estimated model API cost per 3~h MS-RSI run is \$6.23--12.50 for Claude Code, \$5.82--9.72 for Codex, \$10.65--27.71 for Qwen Code, and \$4.87--10.86 for OpenCode with DeepSeek (Appendix~\ref{sec:results-cost}).
This one-time discovery, about 3~h and \$10 per run, is amortized across all recordings compressed thereafter.
At runtime, the resulting standalone Python codecs achieve median single-core throughputs of 2.9~MB/s for encoding and 32.2~MB/s for decoding while meeting the $T_{\min}$ floor (Appendix~\ref{app:codec-resources}).
Gzipped codec source modules occupy 2.8--15.2~KiB (78.7~KiB for one codec with embedded probability tables), adding $<0.25\%$ to the compressed test collection.
Thus, codecs can be stored and distributed alongside the data at negligible overhead.

\begin{figure*}[t]
\centering
\begin{overpic}[width=\textwidth,percent]{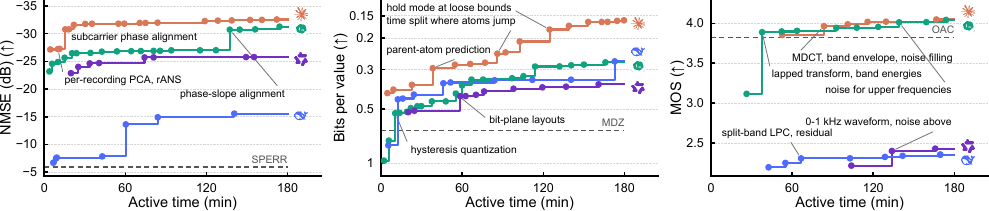}
\put(1,0.8){\panellabel{(a)}}
  \put(35,0.8){\panellabel{(b)}}
  \put(69,0.8){\panellabel{(c)}}
\end{overpic}
\caption{\caplead{Discovery trajectories.} Best dev score so far: (a) Wi-Fi CSI, (b) molecular dynamics, (c) speech. See Appendix Fig.~\ref{fig:trajectories-all} for all runs. OAC: Opus Audio Codec.}
\label{fig:trajectories}
\end{figure*}

\subsection{Agent Behavior and Discovered Codecs}
\label{sec:results-built}

We inspect the agents' discovery trajectories and the resulting codecs. Appendix~\ref{app:runs} provides details for all tasks and agents.

\header{Physical structure understanding.}
Agents achieve their largest gains by inferring the physical structure of unfamiliar signals.
On ECG, given only a description of the 12 leads, Claude Code rediscovers the linear lead redundancy (four limb leads can be derived from leads I and II) and the quasi-periodic cardiac cycle, subtracting a learned heartbeat template to improve dev NMSE by $5.3$~dB net of templates.
Moreover, all four agents recognize when hardware artifacts violate these physical laws, automatically falling back to 12-lead coding on a corrupted recording with severe clipping.
Similarly, on Wi-Fi CSI (Fig.~\ref{fig:trajectories}(a)), raw frames appear uncorrelated over time, misleading Qwen Code's first session into ruling out temporal coding.
Claude Code and Codex instead diagnose that per-frame hardware phase shifts and subcarrier phase slopes mask the underlying wireless channel; removing this phase rotation exposes the true physical redundancy, yielding immediate $3.5\text{--}3.7$~dB jumps.

\header{Objective-driven discovery.}
Agents adapt predictors and representations to the rate--fidelity specification, reproducing a familiar principle of expert codec design.
Given the same chest X-rays, Claude Code builds a block-adaptive 16-neighbor $L_1$ linear predictor with wavefront rANS for lossless coding, but switches to a 6-level CDF 9/7 wavelet with RD-optimized quantization for lossy PSNR.
Error bounds also shift mechanisms within a task.
On the climate task, Claude Code and Codex use horizontal or linear prediction at $r=10^{-2}$ but Lorenzo or cubic/six-point multiscale interpolation at $10^{-4}$.
On molecular dynamics (Fig.~\ref{fig:trajectories}(b)), Claude Code finds that $98.9\%$ of atoms in the probed recordings move so little that one fixed position per atom meets the $10^{-3}$ error bound.
Its ``hold mode'' stores these positions once, avoiding the cost of encoding every small movement.

\header{Self-correction and collaboration.}
The molecular-dynamics task (Fig.~\ref{fig:trajectories}(b)) illustrates how later sessions correct and build on earlier ones because harness facts are kept separate from agent claims.
In Session~1 of Claude Code's run, a quick check suggests that $98\%$ of atoms exactly repeat another atom's movement sequence, allowing shared sequences to be stored once and reused.
Session~2 checks the sequences directly and finds that almost all differ, although many atoms move in similar ways.
It therefore predicts one atom's motion from another's and stores the remaining differences, reducing the dev rate from $0.388$ to $0.274$~bpv.
The session's report also flags sudden jumps that break these relationships.
Following this lead, Session~3 verifies the jumps and compresses the intervals between them separately ($0.241$~bpv).
Sessions~4--7 refine prediction and coding to reach $0.159$ dev bpv and $0.166$ test bpv; MDZ uses $4.1\times$ as many bits on test data.

\header{Different codecs despite the same insight.}
Recognizing a useful signal property does not by itself produce a high-quality codec.
On speech (Fig.~\ref{fig:trajectories}(c)), Claude Code, Codex, and Qwen Code all save bits by reconstructing some high-frequency content from synthetic noise and stored energy levels.
Claude Code and Codex combine this with transform coding of lower frequencies, reaching $4.05$ and $4.04$ MOS on the dev split, above OAC's $3.82$.
Qwen Code also uses the noise-synthesis idea, but combines it with coarse waveform quantization below $1$~kHz and reaches only $2.43$ dev MOS.
Its probes show that difficult 6~kbps utterances remain at $1.0$~MOS unless both the low-frequency waveform and the high-frequency energy estimates are sufficiently accurate, a combination its codec struggles to fit within the byte budget.

\begin{figure}[t]
\centering
\includegraphics[width=\columnwidth]{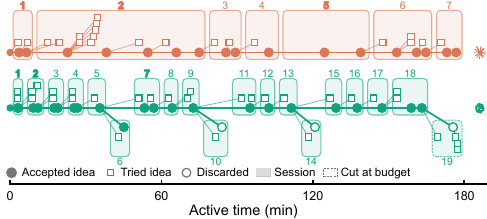}
\caption{\caplead{Discovery traces.} Two examples from the molecular-dynamics task. See Appendix Fig.~\ref{fig:session-trees-all} for all runs and Tab.~\ref{tab:decisions} for the key decisions (bold numbers).}
\label{fig:session-trees}
\end{figure}

\header{Discovery dynamics.}
MS-RSI naturally encourages agents to form a tree of ideas that preserves alternative codecs and lets agents revisit earlier decisions.
Across ten tasks and four agents, the traces retain 366 sessions (321 with kept ideas, 14 with discarded ideas, and 31 with failed ideas) and 804 partial-dev and 608 full-dev evaluation attempts.
Fig.~\ref{fig:session-trees} shows two agents' discovery traces for the molecular-dynamics task.
Agents perform substantial experimentation inside sessions: Claude Code's second session alone contains five full evaluations and eleven probes.
We also observe that agents have their own distinct exploration strategies.
Codex favors shorter, more frequent sessions with rapid iteration, while Claude Code tends to conduct longer sessions with more extensive internal experimentation.
The tree also allows a promising ancestor to support a new direction: Codex's Session~7 branches from Session~5, bypassing Session~6's marginal compression gain to recover runtime headroom.
This branch improves from $0.452$ to $0.368$ dev bpv and leads to the final $0.273$~bpv codec.
Thus, the tree supports continued improvement while keeping earlier codecs available when a different path becomes useful.

 \section{Related Work}
\label{sec:related}

\header{Hand-designed and learned codecs.}
General-purpose scientific compressors such as ZFP, SZ3, and SPERR provide transform, prediction, and wavelet pipelines with configurable error bounds~\cite{lindstrom2014zfp,liang2023sz3,li2023sperr}.
They are general yet do not fully exploit additional modality-specific structure that requires expert pipeline design.
For example, MDZ specializes prediction for molecular dynamics within the SZ3 ecosystem~\cite{zhao2022mdz}.
Others include SPIHT-based ECG compression~\cite{lu2000spiht} and established media codecs such as JPEG, JPEG~2000, JPEG~XL, and the Opus Audio Codec~\cite{wallace1991jpeg,skodras2001jpeg2000,alakuijala2019jpegxl,valin2012opus}.
These methods demonstrate the value of domain knowledge, but require costly engineering for each modality.
Learned codecs instead acquire structure from data~\cite{ladune2023coolchic,kim2024c3}, but overfitted codecs train a network for every input during encoding, incurring high computational cost.
\name{} shows that agents can discover such structure and implement lightweight specialized codecs that outperform expert-designed methods, enabling scalable discovery across modalities.

\header{Agent-driven discovery and evaluation.}
FunSearch and AlphaEvolve combine model-generated program changes with evaluator feedback and a database of scored programs~\cite{romeraparedes2024funsearch,novikov2025alphaevolve}.
ADRS applies automated search to systems problems~\cite{cheng2025adrs}, while The AI Scientist-v2 organizes research experiments through agentic search~\cite{yamada2025aiscientistv2}.
Concurrent work uses coding agents for lossless compression of fixed text datasets~\cite{iachnyk2026synthesized} and individual files~\cite{leviathan2026coding}, synthesizing a separate codec for each input.
In contrast, \name{} applies experimental discovery under a variety of execution constraints and rate--fidelity specifications, both lossless and lossy, to find a compressor that generalizes across signals from a modality.
Because agents can exploit flaws in their objectives~\cite{baker2025monitoring}, \name{} couples discovery with a controlled execution and evaluation environment.
 \section{Future Work and Conclusion}
\label{sec:conclusion}

\header{Future work.}
First, future work could optimize compression jointly with downstream tasks and hardware requirements such as latency, memory, and energy.
Second, studying transfer across datasets would help determine when to reuse, refine, or generate a codec.
A third direction is how to allocate effort across the growing tree.
Policies could use verified scores and runtime margins to choose between deepening a branch and revisiting an earlier codec.
Finally, the tree could enable multi-agent discovery with exploration in complementary branches and sharing of verified findings.

\header{Conclusion.} We presented \name{}, an open-source tool with which AI agents automatically discover lightweight compressors across modalities with configurable rate--fidelity specifications.
Agents accumulate domain knowledge across sessions that hand over reports rather than one growing conversation, using $2.3$--$4.2\times$ less input context per model call at comparable codec quality.
The controlled task environment and independent evaluator guard against metric hacking and overfitting.
Across nine datasets, five rate--fidelity specifications, and four agents, \name{}'s best codecs outperform each task's strongest general-purpose or domain-specific compressor by $6.5$--$27.9$~dB NMSE on sensing data and $13.5$--$75.8\%$ in bits on scientific data, and surpass expert-designed media codecs with $3.1\%$ fewer bits on lossless chest X-rays, $0.31$~dB higher PSNR, and $0.27$ higher MOS.
These results suggest that AI agents can automatically discover competitive compressors across modalities.
\name{} can help researchers store and exchange datasets economically, supporting scalable learning for AI and sensing.
 
\bibliographystyle{ACM-Reference-Format}
\bibliography{references,references-arxiv}

\section*{Appendix}
\appendix

\section{Evaluation Setup and Comparison Controls}
\label{app:agents}

These settings serve two goals: agents run under comparable conditions, and any compression structure they use must come from the data.
A few scaffold-specific settings exist only so that a scaffold can run unattended; they contain no facts about the data.

\subsection{Prompts and General Controls}

Each session runs headless in a container, with the scaffold's unattended flags.
Learned memory is off, and each session has a private home directory whose settings are regenerated at every launch.
The container has no network, and a host-side relay passes connections only to the model providers' hosts.
Web search and fetch tools are removed.

For a given task, every agent receives the same task instructions and session prompts.
The task instructions, a file in the run's repository, give the metric and limits, the input format, the evaluation rules, and the rules of the search workflow.

\header{Session prompt.}
Every MS-RSI session receives this prompt.
In the prompt, ``tree search'' means MS-RSI, ``node'' means a session, \texttt{program.md} is the task instructions, and \texttt{\{node\}} is the session's number.

\begin{promptblock}
You are node \texttt{\{node\}} of a tree search. Read program.md first.

Work on one idea in this session: a single change you can state in one sentence, plus any tuning of that change. You decide what counts as one idea. Commit every version you evaluate in full, including worse ones. Explore on part of the dev set without committing (program.md, Evaluations). Then write REPORT.md and end your turn.

Before you choose, read /reports/INDEX.md and the earlier reports /reports/node-MMM.md. The index is written by the harness: its numbers are facts. The reports are notes from other sessions: verify a claim before you rely on it.

Then choose your start point and your idea. best is checked out on branch node/\texttt{\{node\}}. Any other start point listed in /reports/INDEX.md, kept, discarded or failed, is equally allowed. Your report says why you chose your start point.

Write REPORT.md at the repository root and do not commit it. It starts with this header:

\texttt{-{}-{}-}\\
\texttt{node: \{node\}}\\
\texttt{parent: \textless the node number of your start point, e.g. 000\textgreater}\\
\texttt{change: \textless one sentence\textgreater}\\
\texttt{change\_type: structural \textbar{} parameter-only}\\
\texttt{-{}-{}-}

change\_type is parameter-only when the change only sets new values for parameters that already exist; otherwise it is structural.

After the header, write what you think a later session needs. Suggested topics: what you tried and why; what you found about the data; ideas you screened out; ideas not yet tried. A parameter-only node may leave the body empty.

Two rules apply to everything in the body:\\
1. Every claim carries its evidence: what was measured, on how much data, and whether it was an offline estimate or a full evaluation. Example: ``rejected: score 0.02 worse on 2 recordings, offline estimate''.\\
2. Keep facts and claims apart. INDEX.md holds the facts. Your report holds claims.

Style: short sentences. One claim per bullet. Numbers with units. The same term for the same thing. Keep the report concise.

Work without asking for confirmation; nobody will answer.
\end{promptblock}

\header{Prompt nudge.}
\label{app:nudge}
On media datasets (chest X-ray and speech), the session prompt adds this paragraph for every agent, before ``Then choose your start point'':

\begin{promptblock}
This data comes from one particular source, and general-purpose codecs for this kind of data are mature: re-implementing their standard designs will at best match them. Before you choose an idea, look for structure particular to these recordings. Inspect them directly, for example plot or render a few and look at them, and measure what holds across many of them: what they share, what repeats, what never occurs. Prefer ideas built on what you find.
\end{promptblock}

We tested the nudge with one pair of Claude Code runs on chest X-ray PSNR.
The default run never opened a rendered image and reached 46.652 dB on dev; the nudged run opened rendered images ten times across five of its seven sessions and reached 46.757 dB.
Although the score gain is small, this pair suggests that the nudge encourages agents to inspect the data more closely, so we keep it.

\header{Data descriptions.}
Agents also read a short description of each dataset.
Its opening paragraph is below; the rest of the file covers file formats and the data loader.
The bold labels are ours, and agents do not see them.

\begin{promptblock}
\textbf{FMCW radar, human motion.} The input consists of int16 components with per-frame value shape (64, 3, 4, 128), axes chirp, tx, rx, sample and 196608 stored components. The frame rate is 5.0 Hz. Each pair of complex values is stored as [I0, I1, Q0, Q1] in the raw component stream.

\textbf{FMCW radar, vital signs.} The input consists of int16 components with per-frame value shape (2, 1, 4, 256), axes chirp, tx, rx, sample and 4096 stored components. The frame rate is 20.0 Hz. Each pair of complex values is stored as [I0, I1, Q0, Q1] in the raw component stream.

\textbf{Wi-Fi CSI.} The input consists of int8 components with per-frame value shape (3, 3, 30), axes tx, rx, subcarrier and 540 stored components. The frame rate is 1600.0 Hz. Each complex value is stored as an interleaved [I, Q] pair.

\textbf{ECG, 12-lead.} Each frame contains the twelve ECG leads at 500 Hz, in digital ADC counts stored as int16. Each recording is a concatenation of consecutive 10-second records of 5,000 frames. Record boundaries are every 5,000 frames, so the signal may jump at those boundaries. A recording normally contains 100 records; the final recording of a split can contain fewer. The lead order is I, II, III, aVR, aVL, aVF, V1, V2, V3, V4, V5, V6.

\textbf{Climate simulation.} Each recording contains one 1800 $\times$ 3600 atmospheric scalar field. Axis 0 indexes fields; rows and columns retain their stored order. Values are native float32 components.

\textbf{Molecular dynamics.} Each float32 frame gives one position coordinate for 106,711 atoms in fixed atom order. Frames are simulation time steps, and a recording contains consecutive steps of one coordinate axis. Recordings normally contain 117 steps; one source block has 115. All three coordinate axes occur in each split.

\textbf{X-ray laser detector.} Each frame is one calibrated float32 detector event with 32 panels, each 185 $\times$ 388 pixels. The stored panel, row and column layout is preserved. Each recording contains thirteen selected events in their recorded order. Axis 0 indexes detector events.

\textbf{Chest X-ray.} Each frame is one 1024 $\times$ 1024 single-channel 8-bit radiograph. A recording normally contains ten images; the final recording of a split can contain fewer. Axis 0 indexes images, and each image retains its stored row and column order.

\textbf{Speech.} Each recording contains mono speech at 16 kHz, stored as native int16 digital samples in an N by 1 array. Axis 0 indexes consecutive samples; axis 1 is the single channel. A recording concatenates several speech segments without adding silence, so the waveform may jump between segments.
\end{promptblock}

\subsection{Claude Code, Codex CLI, and Qwen Code Configurations}

These three scaffolds keep their own system prompts and receive no added guidance.

\begin{sloppypar}
\header{Claude Code.}
Version 2.1.285 runs \texttt{claude-\allowbreak opus-\allowbreak5-5} at high effort through Anthropic.
Memory is off through \texttt{autoMemoryEnabled: false} and \texttt{CLAUDE\_\allowbreak CODE\_\allowbreak DISABLE\_\allowbreak AUTO\_\allowbreak MEMORY=1}.
The copy of \texttt{\textasciitilde/.claude.json} in the private home omits its \texttt{projects} and \texttt{githubRepoPaths} entries.
WebSearch and WebFetch are denied.
ScheduleWakeup, CronCreate, CronDelete, CronList, Monitor, PushNotification, RemoteTrigger, ListAgents, and SendMessage are removed.
Claude Code still loads the account's skills and plugins into the private home; the harness does not change them.
A foreground command runs for at most 10 minutes.

\header{Codex CLI.}
Version 0.164.0 runs \texttt{gpt-\allowbreak6.1-sol} at high effort through OpenAI.
Memory is off through \texttt{features.\allowbreak memories=false}, \texttt{memories.\allowbreak generate\_memories=false}, and \texttt{memories.\allowbreak use\_memories=false}, in the config and as fixed overrides.
Web search is disabled: \texttt{web\_search} is set to \texttt{"disabled"}.
ChatGPT apps and plugins are off.

\header{Qwen Code.}
Version 0.26.1 runs \texttt{qwen/\allowbreak qwen3.8-\allowbreak2.4t-a95b} through OpenRouter, pinned to Together, at default effort, which sends no reasoning override.
Memory extraction, recall, consolidation, and automatic skill learning are off, and the memory tools are disabled.
Web search and fetch are disabled.
The \texttt{advisor} tool is disabled because every call failed on the pinned endpoint.
A foreground command runs for at most 10 minutes.
\end{sloppypar}

\subsection{OpenCode Configurations}

\begin{sloppypar}
Version 2.2.3 runs \texttt{deepseek/\allowbreak deepseek-\allowbreak v4-pro-\allowbreak0813} through OpenRouter, pinned to CoreWeave's 8-bit (fp8) endpoint, at default effort, so requests carry no reasoning field.
The config allows only the OpenRouter provider and sends the pinned provider with every request.
The helper agent that titles sessions is off, and context compaction and subagents use the session's model.
Sharing, update checks, model fetches, the language server, and formatters are off.
The tools are \texttt{shell}, \texttt{read}, \texttt{write}, \texttt{edit}, \texttt{glob}, \texttt{grep}, \texttt{skill}, \texttt{subagent}, and \texttt{todowrite}.
Code Mode, questions, image generation, schedules, goal mode, the worktree, session and model tools, the MCP-resource tools, and the local model-server providers are off.
Web fetch, web search, and OpenCode's two built-in skills are denied.
The stores that OpenCode keeps across sessions are off or unreachable, so that no data persists across sessions.
Sessions run as \texttt{opencode run -{}-standalone -{}-auto}.
A plugin for OpenCode keeps a headless session waiting for its own background jobs' completion notices, for at most 30 minutes per wait.
Without it, the CLI would exit when the session went idle, and the job with it.
The plugin also keeps subagents on the session's model, which would otherwise bypass the pinned provider.
\end{sloppypar}

\header{Added guidance.}
Every OpenCode run in this paper adds three layers of guidance.
Each agent should run under conditions where it works.
Pilot runs settled the layers below.
They cover process only: they contain no facts about the data and nothing about the time budget.
The system prompt and the command cap suit any unattended coding session.
Only the clarification file is written for compression tasks: it restates the task instructions' limit on exploring the dev set and sets a pace for full evaluations, and its text is the same on all ten tasks.

\header{System prompt.}
OpenCode installs this text as the system prompt of its main (build) agent.
It adapts OpenCode~2's MIT-licensed generic prompt for unattended sessions: the parts that assume a person is present are removed, and the unattended rules are ours.
OpenCode fills \texttt{\$\{OPENCODE\_\allowbreak TOOL\_\allowbreak GUIDANCE\}} with its own tool guidance.
In the quoted prompt below, ``harness'' refers to the OpenCode scaffold.

\begin{promptblock}
You are an AI agent running in OpenCode, a coding agent harness. In this session you work alone: the task is given in the first message, and no one reads your messages or answers questions while you work. Complete the task using the tools you have available.

\textbf{Working without a person}
\begin{itemize}
  \item No one is present. Never ask a question or wait for a reply. When something is unclear, choose the most reasonable reading, note the choice where the task asks for notes, and keep going.
  \item Keep working until the task is done. Do not stop to report progress or to ask for confirmation: a reply without a tool call ends your turn, and the session ends with it unless a background command is still running.
  \item Committing is part of the task. Commit your changes as the task's instructions say, without waiting to be asked.
  \item Keep a task list with the todowrite tool: write your plan at the start, mark each step in progress and done as you go, and add steps when you find new work.
  \item Check your own work. Run what you changed, read the output and confirm the result before you rely on it or build on it.
  \item Do not sleep or poll in a loop to wait for something. Run a command that may take more than a few minutes with \texttt{background: true}: it returns at once, and its output arrives in a notice when it finishes. While it runs, work on steps that do not depend on it; when nothing else is left, end your reply and the notice resumes you.
\end{itemize}

\textbf{Harness}
\begin{itemize}
  \item Text you write outside tool calls goes to the session log only: keep it short, and never use it in place of a tool.
  \item \texttt{\textless system-reminder\textgreater} blocks are harness instructions, not user-authored content. Read and follow them.
  \item Prefer parallelizing independent tool calls.
\end{itemize}
\texttt{\$\{OPENCODE\_TOOL\_GUIDANCE\}}

\textbf{Working in codebases}
\begin{itemize}
  \item Use clear file paths when referring to files.
  \item Keep changes consistent with the structure, naming, style, and patterns of the surrounding code.
  \item Treat unfamiliar files or changes as potential user work and investigate before deleting or overwriting them.
\end{itemize}
\end{promptblock}

\header{Clarification file.}
The harness writes this text into the repository root as \texttt{AGENTS.md}, read-only and outside git.
OpenCode loads it into the model's context.

\begin{promptblock}
\textbf{Measuring and pacing}

\textbf{Measuring.} program.md's Exploration paragraph lets you run the evaluator on uncommitted code only on some of the dev recordings. This holds for any way of measuring: neither your own scripts nor the evaluator run one recording at a time may cover the whole dev set. A script that estimates size or error over every dev recording counts too: explore on one or two recordings. When you want a whole-dev number, including its timing, commit and run a full evaluation.

\textbf{Pacing.} In each session, commit and run your first full evaluation within about 20 minutes of starting, even for a small change. Check the time with \texttt{date}. Run a full evaluation with the shell tool's \texttt{background} option, not with \texttt{\&} or \texttt{nohup}, and wait for its completion notice instead of polling. Keep every exploratory command under about 5 minutes. After each full evaluation, decide whether to continue this idea or write the report and end the session.
\end{promptblock}

\header{Command cap.}
A plugin caps every foreground shell command at 10 minutes, as in Claude Code and Qwen Code.
A requested timeout of 0, or one above the cap, is lowered to 600,000 ms.
Background commands are not capped.
The plugin changes four texts the model sees.

\noindent\emph{The shell tool's description,} in place of OpenCode's sentence ``Commands accept an optional timeout, background commands have no timeout by default.'':
\begin{promptblock}
Foreground commands accept an optional timeout of at most 600000 ms (10 minutes), 120000 ms by default; 0 or a larger value is lowered to 600000. Background commands have no time limit: run work that may take longer than 10 minutes in the background.
\end{promptblock}

\noindent\emph{The description of the} \texttt{timeout} \emph{parameter:}
\begin{promptblock}
Timeout in milliseconds for a foreground command, at most 600000 (10 minutes); 0 or a larger value is lowered to 600000. Defaults to 120000. Background commands have no timeout by default.
\end{promptblock}

\noindent\emph{The note when a command reaches the cap:}
\begin{promptblock}
Command exceeded timeout of 600000 ms. The 10-minute limit (600000 ms) for foreground commands is fixed: a larger timeout does not help. Run work that takes longer with background: true; you are notified when it finishes.
\end{promptblock}

\noindent\emph{Appended to the note when a command reaches a shorter timeout:}
\begin{promptblock}
Foreground commands can take at most 600000 ms (10 minutes); run work that takes longer with background: true.
\end{promptblock}

\section{Evaluation Protocol}
\label{app:evaluation}

This appendix expands the scoring conventions, baseline implementations, and execution details summarized in \S\ref{sec:setup}.

\subsection{Data and Specifications}
\label{app:specs}

\header{Splits.}
Each test split holds units absent from dev: rooms, children, takes, patients, fields, blocks of time steps, detector events, images, or speakers.
On speech, a recording is one speaker's chapter.

\header{Rate--fidelity specifications.}
On sensing tasks, recordings are averaged with weights equal to their frame counts, and, following Bj{\o}ntegaard-style curve averaging~\cite{bjontegaard2001}, the four compression ratios have weights 1, 3, 3, and 1.
Each recording must decode to finite values and fit $\lfloor \text{native bytes}/\text{ratio} \rfloor$ bytes, headers included.
On scientific tasks, the error bound is SZ3's relative mode~\cite{liang2023sz3} applied to each recording.
Bits are pooled over the recordings at each operating point, and the score is $(R_{10^{-2}} + 4R_{10^{-3}} + R_{10^{-4}})/6$ using the same curve average above.
Every value must lie within the bound in float64, with no tolerance.
On lossless chest X-ray, bits are pooled over all pixels, and decoding must be bit-exact.
On chest X-ray PSNR, the three rates also have weights 1, 4, and 1.
Each image is coded alone within $\lfloor \text{rate}\times\text{pixels}/8 \rfloor$ bytes.
The MSE is floored so that PSNR caps at 100 dB.
On speech, we use ViSQOL v3.3.3 with its lattice model, and the three rates have the same weights 1, 4, and 1.
Each recording must fit rate $\times$ duration$/8$ bytes.
Every MOS must be finite and in $[1, 5]$.

The codec time limit implied by $T_{\min}$ is the dev component count divided by 500,000 scalar components/s, at least 60 s, unless the dataset states its own; the radar and Wi-Fi datasets state 300 s.
For PSNR, the limit sums the image workers at each operating point.
The limit applies on full dev only, never on test.

\subsection{Baselines}
\label{app:baselines}

Baselines run through the same evaluator as the agents' codecs.
On scientific tasks, we pass each recording's error bound directly to each compressor's absolute-error control (ZFP's fixed accuracy, SZ3's absolute mode, and SPERR's point-wise error mode).
The correction in \S\ref{sec:setup} encodes once, decodes during encoding, and finds violations with the evaluator's exact checker.
A violation left after decoding makes the evaluation invalid.
JPEG 2000 exposes only a fixed-quality control, which we search in 0.1 dB steps, so it leaves 1--2\% of its byte budget unused.
On molecular dynamics, MDZ~\cite{zhao2022mdz} runs at its defaults in SZ3 v3.4.0; its authors evaluated it on the same file.
On ECG, compressionKIT's wavelet and SPIHT coder~\cite{compressionkit,lu2000spiht} runs unchanged in Python, with every byte counted.
On speech, we use the Opus Audio Codec (OAC) through libopus v1.6.1.

\subsection{Agents and Runs}
\label{app:agents-runs}

\header{Budget and image.}
Usage-limit pauses are not charged against the 3 h budget.
The container image holds Python 3.11.10, NumPy 2.1.2, SciPy 1.17.1, git, and ViSQOL v3.3.3.

\header{Dev and test.}
A single-session run's final codec is its best kept commit on dev.
Test scoring runs in a fresh environment with read-only data, and the test score is accepted only after the codec's dev score reproduces the run's archive to three decimals.

\subsection{Context Efficiency and Codec Quality}
\label{app:context}

For the cross-task workflow summary in Fig.~\ref{fig:context}, we express each run's gain as the strongest baseline's bitrate or linear NMSE divided by the codec's value, following benchmark practice~\cite{sehgal2026formulacode}.
We take the geometric mean over the six agent--task pairs~\cite{fleming1986benchmark}.
Whiskers are within-pair standard deviations computed in log space after removing between-pair differences, with the Cousineau--Morey correction for two workflows~\cite{cousineau2005within,morey2008normalized}.
Tab.~\ref{tab:workflow-pairs} lists the six pairs' test scores.

\begin{table}[t]
  \centering
  \caption{\caplead{Matched workflow comparisons.} Test scores; context is the ratio of single-session to MS-RSI mean input tokens per call.}
  \label{tab:workflow-pairs}
  \footnotesize
  \setlength{\tabcolsep}{5pt}
  \begin{tabular}{@{}lrrr@{}}
    \toprule
    Agent & MS-RSI & Single & Context \\
    \midrule
    \multicolumn{4}{@{}l}{\textit{Human-motion radar: NMSE (dB), lower is better}} \\
    Claude Code & $-36.46$ & $-36.99$ & $2.3\times$ \\
    Codex & $-36.31$ & $-35.51$ & $2.5\times$ \\
    \midrule
    \multicolumn{4}{@{}l}{\textit{Climate simulation: bpv, lower is better}} \\
    Claude Code & 0.740 & 0.591 & $3.2\times$ \\
    Codex & 0.637 & 0.631 & $2.7\times$ \\
    \midrule
    \multicolumn{4}{@{}l}{\textit{Chest X-ray lossless: bpp, lower is better}} \\
    Claude Code & 2.439 & 2.441 & $3.5\times$ \\
    Codex & 2.770 & 2.585 & $4.2\times$ \\
    \bottomrule
  \end{tabular}
\end{table}

On human-motion radar, Codex makes 802 model calls under MS-RSI versus 205 in a single session; on climate simulation, it makes 689 versus 242.
These higher call counts increase total input tokens despite the smaller inputs per call.
For Claude Code's climate pair, recorded cost falls from \$12.81 to \$11.12 under MS-RSI, and for lossless chest X-rays from \$14.18 to \$12.36: reductions of 13.2\% and 12.8\%.

\subsection{Discovery and Deployment Overhead}
\label{app:overhead}

\header{Token use and cost estimates.}
\label{sec:results-cost}
Tab.~\ref{tab:run-cost} reports token usage across all ten MS-RSI tasks for each agent.
Cache reads account for 87.4--96.9\% of these agents' aggregate inputs, so token totals do not directly reflect API charges.
Claude Code and OpenCode use recorded scaffold dollar totals; Codex and Qwen Code use measured token usage at published prices.\footnote{For Codex, we apply \href{https://developers.openai.com/api/docs/models/gpt-6.1-sol}{GPT-6.1 Sol's published prices} of \$2.00, \$0.10, and \$10.00 per million uncached input, cached input, and output tokens, respectively. All ten Codex runs remain below the 272k-token threshold for higher long-context prices; their peak calls contain 67.8--101.2k input tokens. For Qwen Code, the \href{https://openrouter.ai/api/v1/models/qwen/qwen3.8-2.4t-a95b/endpoints}{pinned Together endpoint} charges \$2.00, \$0.25, and \$6.00 for those same token categories, without a separate cache-write charge. Prices were checked at the time of writing.}

\begin{table}[t]
  \centering
  \caption{\caplead{Usage and cost per MS-RSI run.} Ranges over ten tasks; cache share pools input tokens.}
  \label{tab:run-cost}
  \footnotesize
  \setlength{\tabcolsep}{3pt}
  \begin{tabular}{@{}lrrrr@{}}
    \toprule
    Agent & Input (M) & Output (k) & Cache (\%) & Est. (\$) \\
    \midrule
    Claude Code & 10.8--18.0 & 107--253 & 96.7 & 6.23--12.50 \\
    Codex & 23.6--44.6 & 180--260 & 96.9 & 5.82--9.72 \\
    Qwen Code & 17.2--50.1 & 174--552 & 87.4 & 10.65--27.71 \\
    OpenCode with DeepSeek & 27.5--70.1 & 480--825 & 95.2 & 4.87--10.86 \\
    \bottomrule
  \end{tabular}
  \par\smallskip
  \parbox{\columnwidth}{\footnotesize Input includes cache reads and writes; output includes reasoning.}
\end{table}

\header{Codec throughput and implementation size.}
\label{app:codec-resources}
For each operating point, throughput is the sum of uncompressed input bytes divided by the sum of encoder or decoder seconds across test recordings; MB denotes $10^6$ bytes.
The times cover codec execution, excluding agent inference and fidelity scoring such as ViSQOL.
These are the single-threaded evaluation timings; using multiple cores would show higher throughput.
Across all 40 codecs and 128 operating points, encoding spans 0.57--30.8 MB/s and decoding 0.76--999.4 MB/s.

The medians in \S\ref{sec:results-resources} are taken first across operating points for each codec, then across the 40 codecs.
The implementations are Python modules using NumPy and standard compression libraries.

Implementation size includes the complete scored Python module: encoder, decoder, fixed tables, and comments.
We compress it with gzip level 9; KiB denotes 1,024 bytes.
Shared runtime dependencies and the harness's common \texttt{data\_io} format-conversion helpers are excluded.
Before gzip, 39 modules occupy 8.3--45.4 KiB; OpenCode's PSNR codec occupies 911 KiB because it embeds fixed category and run-length probability tables fitted on dev.
Implementation size measures code distribution volume, separately from the recording-specific side information already counted in the compressed bitstream.
For distribution overhead, we store one gzipped module with the entire compressed test collection at one operating point.
The added fraction is module bytes divided by the sum of compressed bitstream bytes over all test recordings.
Across all 128 codec--operating-point combinations, the median is 0.00768\% and the maximum is 0.2461\%, attained by OpenCode's PSNR codec at 0.25 bpp (80,551 source bytes over 32,730,868 bitstream bytes).
Relative to uncompressed test data, the maximum is 0.007682\%.
These percentages exclude container framing and shared runtime dependencies.

\section{All MS-RSI Runs}
\label{app:runs}

\begin{figure*}[t]
\centering
\includegraphics[width=\textwidth]{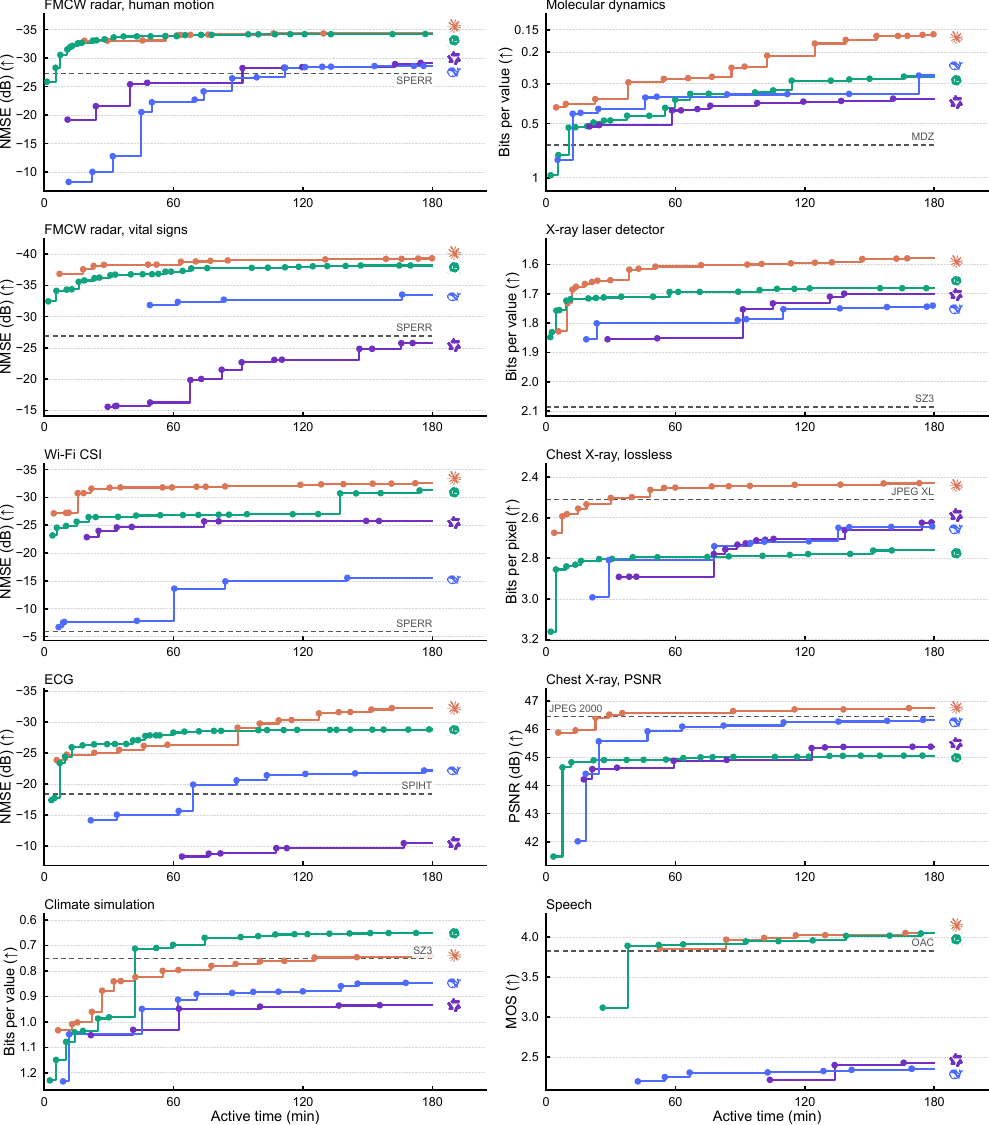}
\caption{\caplead{Discovery trajectories on all ten tasks.} Best dev score so far; dashed: strongest baseline. OAC: Opus Audio Codec.}
\label{fig:trajectories-all}
\end{figure*}

\begin{figure*}[p]
\centering
\includegraphics[width=\textwidth]{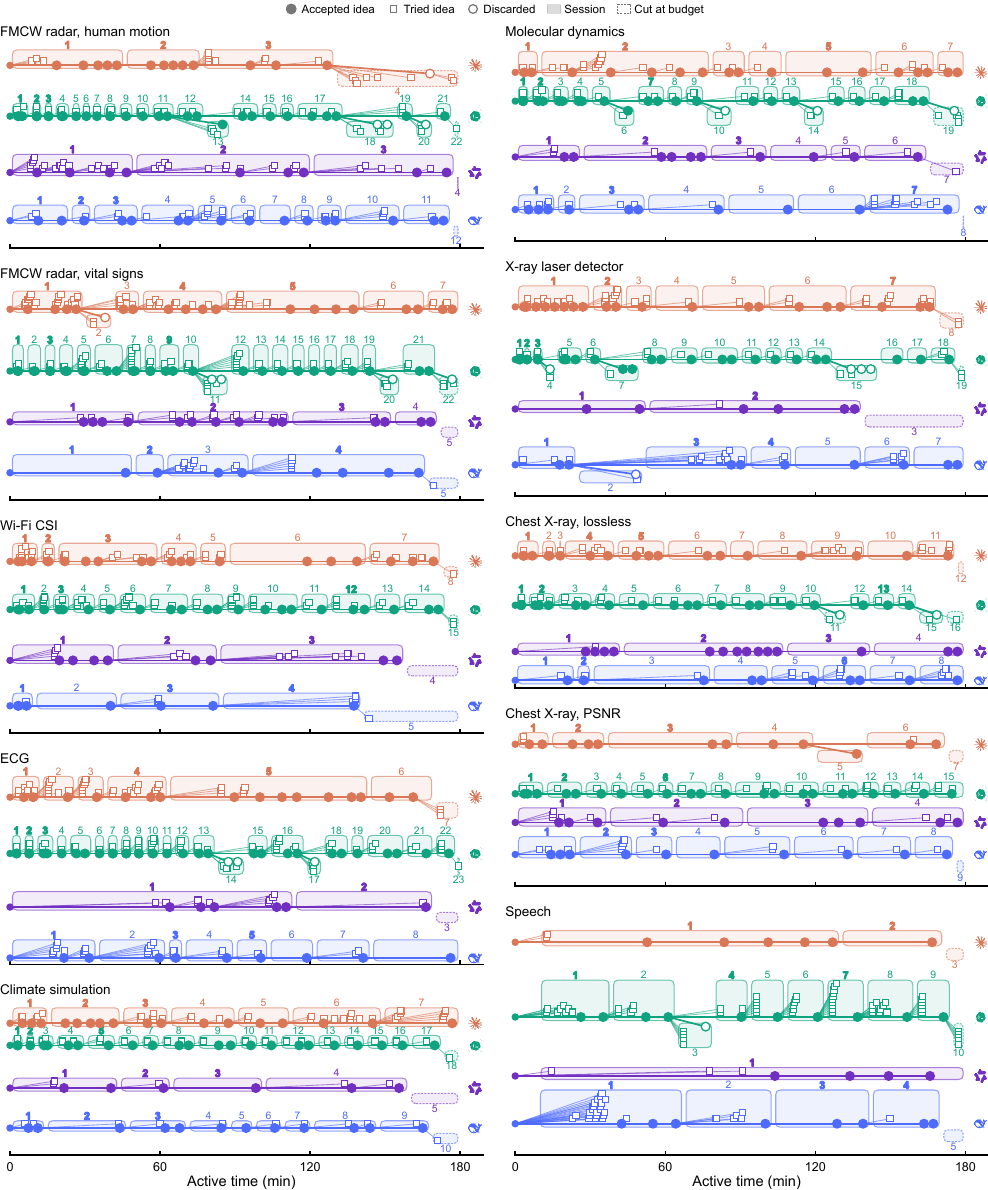}
\caption{\caplead{Discovery traces on all ten tasks.} Rows in each panel, top to bottom: Claude Code, Codex, Qwen Code, OpenCode with DeepSeek. Bold session numbers are the key decisions in Tab.~\ref{tab:decisions}.}
\label{fig:session-trees-all}
\end{figure*}

Figs.~\ref{fig:trajectories-all} and~\ref{fig:session-trees-all} extend Figs.~\ref{fig:trajectories} and~\ref{fig:session-trees} to all MS-RSI runs, with the same encodings.
Tab.~\ref{tab:decisions} names the key decisions behind each run's largest gains.

\begin{table*}[p]
  \centering
  \caption{\caplead{Key decisions in all MS-RSI runs.} Each run's three largest dev-score gains on the path to its best codec: session (S, bold in Fig.~\ref{fig:session-trees-all}), the agent's stated change, and the harness's dev score after it. OpenCode runs DeepSeek.}
  \label{tab:decisions}
  \footnotesize
  \begin{tabular*}{\textwidth}{@{\extracolsep{\fill}}llll@{}}
    \toprule
    Agent & \multicolumn{3}{l}{Key decisions (dev score after)} \\
    \midrule
\multicolumn{4}{@{}l}{\textbf{FMCW radar, human motion}: NMSE (dB); starting codec $-$0.47} \\
\addlinespace[3pt]
Claude Code & \textbf{S1} 4-D FFT, dead-zone, LZMA ($-$33.08) & \textbf{S2} context-modeled rANS ($-$34.12) & \textbf{S3} RD-optimized quantization ($-$34.31) \\
Codex & \textbf{S1} framewise FFT, zlib ($-$30.55) & \textbf{S2} bit-plane packing ($-$32.14) & \textbf{S3} dead-zone, fitted offsets ($-$32.67) \\
Qwen Code & \textbf{S1} range-Doppler 2-D FFT ($-$25.66) & \textbf{S2} FFT over frames ($-$28.42) & \textbf{S3} zigzag, zlib, reallocation ($-$29.15) \\
OpenCode & \textbf{S1} block VQ ($-$10.04) & \textbf{S2} range-FFT coding ($-$12.79) & \textbf{S3} 2-D range-Doppler FFT ($-$22.25) \\
\midrule
\multicolumn{4}{@{}l}{\textbf{FMCW radar, vital signs}: NMSE (dB); starting codec $-$0.49} \\
\addlinespace[3pt]
Claude Code & \textbf{S1} range FFT, KLT, DCT, rANS ($-$38.28) & \textbf{S4} trellis-coded quantization ($-$38.98) & \textbf{S5} neighbor-adaptive rANS tables ($-$39.14) \\
Codex & \textbf{S1} range-time Fourier, zlib ($-$34.13) & \textbf{S3} range-bin bit planes ($-$35.78) & \textbf{S9} LZMA on bit planes ($-$37.71) \\
Qwen Code & \textbf{S1} time-mean removal, Lloyd-Max ($-$16.27) & \textbf{S2} closed-loop DPCM ($-$23.12) & \textbf{S3} water-filled bit depths ($-$24.85) \\
OpenCode & \textbf{S1} clutter removal, range FFT ($-$31.85) & \textbf{S2} 4-point DFT over rx ($-$32.35) & \textbf{S4} slow-time DPCM ($-$33.52) \\
\midrule
\multicolumn{4}{@{}l}{\textbf{Wi-Fi CSI}: NMSE (dB); starting codec $-$0.46} \\
\addlinespace[3pt]
Claude Code & \textbf{S1} per-recording PCA, rANS ($-$27.26) & \textbf{S2} phase and slope alignment ($-$30.79) & \textbf{S3} temporal DPCM on PCA ($-$31.81) \\
Codex & \textbf{S1} per-recording PCA ($-$24.88) & \textbf{S3} common-phase alignment ($-$26.47) & \textbf{S12} phase-slope alignment ($-$30.73) \\
Qwen Code & \textbf{S1} full-frame KLT, Lloyd-Max ($-$24.70) & \textbf{S2} canonical Huffman ($-$25.72) & \textbf{S3} temporal prediction ($-$25.77) \\
OpenCode & \textbf{S1} per-pair phase quantization ($-$7.64) & \textbf{S3} rx0 reference, rx residuals ($-$14.92) & \textbf{S4} per-frame linear phase ($-$15.57) \\
\midrule
\multicolumn{4}{@{}l}{\textbf{ECG}: NMSE (dB); starting codec $-$0.12} \\
\addlinespace[3pt]
Claude Code & \textbf{S1} 8 leads, KLT, DCT, rANS ($-$24.71) & \textbf{S4} harmonic-lag contexts ($-$26.33) & \textbf{S5} beat template subtraction ($-$31.61) \\
Codex & \textbf{S1} block DCT, zlib ($-$17.74) & \textbf{S2} PCA across leads ($-$24.40) & \textbf{S3} zigzag coefficient planes ($-$26.23) \\
Qwen Code & \textbf{S1} 8 leads, DCT, Rice codes ($-$9.63) & \textbf{S2} per-segment rate allocation ($-$10.43) &  \\
OpenCode & \textbf{S1} derived leads, DPCM ($-$15.03) & \textbf{S3} bz2 on residuals ($-$19.89) & \textbf{S5} lead-major serialization ($-$21.39) \\
\midrule
\multicolumn{4}{@{}l}{\textbf{Climate simulation}: Bits per value; starting codec 2.368} \\
\addlinespace[3pt]
Claude Code & \textbf{S1} 2-D prediction, LZMA or bz2 (1.002) & \textbf{S2} context-modeled rANS (0.824) & \textbf{S3} lazy Lorenzo quantization (0.796) \\
Codex & \textbf{S1} spatial prediction, zlib (1.149) & \textbf{S2} bit-plane candidates (1.078) & \textbf{S5} multiscale interpolation (0.712) \\
Qwen Code & \textbf{S1} 2-D Lorenzo, LZMA (1.031) & \textbf{S2} 4-row interleaving (0.948) & \textbf{S3} compressed escape list (0.940) \\
OpenCode & \textbf{S1} gradient prediction, LZMA (1.049) & \textbf{S2} context range coder (0.949) & \textbf{S3} four-neighbor contexts (0.891) \\
\midrule
\multicolumn{4}{@{}l}{\textbf{Molecular dynamics}: Bits per value; starting codec 5.888} \\
\addlinespace[3pt]
Claude Code & \textbf{S1} per-atom temporal deltas (0.388) & \textbf{S2} parent-atom prediction (0.274) & \textbf{S5} hold mode (0.171) \\
Codex & \textbf{S1} temporal differences, zlib (0.748) & \textbf{S2} hysteresis quantization (0.524) & \textbf{S7} bit-plane traversal order (0.368) \\
Qwen Code & \textbf{S1} frame DPCM, LZMA (0.510) & \textbf{S2} sparse and dense atom split (0.397) & \textbf{S3} extreme LZMA preset (0.384) \\
OpenCode & \textbf{S1} frame deltas, bz2 or LZMA (0.435) & \textbf{S3} damped-velocity prediction (0.354) & \textbf{S7} smoothed-velocity prediction (0.270) \\
\midrule
\multicolumn{4}{@{}l}{\textbf{X-ray laser detector}: Bits per value; starting codec 2.325} \\
\addlinespace[3pt]
Claude Code & \textbf{S1} causal prediction, rANS (1.654) & \textbf{S2} near-lossless DPCM (1.615) & \textbf{S7} box-mean predictor taps (1.579) \\
Codex & \textbf{S1} Gray-coded bit planes (1.831) & \textbf{S2} LZMA on bit planes (1.756) & \textbf{S3} grid phase search (1.718) \\
Qwen Code & \textbf{S1} LZMA on codes (1.852) & \textbf{S2} 30-tap causal prediction (1.699) &  \\
OpenCode & \textbf{S1} LZMA byte planes (1.801) & \textbf{S3} MED prediction, rANS (1.787) & \textbf{S4} per-frame rANS tables (1.753) \\
\midrule
\multicolumn{4}{@{}l}{\textbf{Chest X-ray, lossless}: Bits per pixel; starting codec 8.000} \\
\addlinespace[3pt]
Claude Code & \textbf{S1} linear prediction, rANS (2.582) & \textbf{S4} per-block predictor bank (2.498) & \textbf{S5} block noise classes (2.451) \\
Codex & \textbf{S1} multiscale interpolation, LZMA (2.855) & \textbf{S2} intensity-grouped residuals (2.813) & \textbf{S13} predictor-phase groups (2.762) \\
Qwen Code & \textbf{S1} MED prediction, LZMA2 (2.891) & \textbf{S2} context-conditioned rANS (2.704) & \textbf{S3} prediction-based contexts (2.661) \\
OpenCode & \textbf{S1} clamp predictor, LZMA (2.992) & \textbf{S2} residual bit planes (2.809) & \textbf{S6} signed-gradient contexts (2.646) \\
\midrule
\multicolumn{4}{@{}l}{\textbf{Chest X-ray, PSNR}: PSNR (dB); starting codec 4.99} \\
\addlinespace[3pt]
Claude Code & \textbf{S1} CDF 9/7 wavelet, LZMA (45.97) & \textbf{S2} context-modeled rANS (46.58) & \textbf{S3} RD-optimized quantization (46.65) \\
Codex & \textbf{S1} large-block cosine coding (44.83) & \textbf{S2} overlap rotations (44.91) & \textbf{S6} local smoothing (44.98) \\
Qwen Code & \textbf{S1} block DCT, LZMA (44.64) & \textbf{S2} frequency-plane order (44.91) & \textbf{S3} tuned LZMA2 contexts (45.38) \\
OpenCode & \textbf{S1} block DCT, Huffman (45.57) & \textbf{S2} Laplacian dead-zone, MMSE (45.93) & \textbf{S3} position-adaptive Huffman (46.10) \\
\midrule
\multicolumn{4}{@{}l}{\textbf{Speech}: MOS; starting codec 1.15} \\
\addlinespace[3pt]
Claude Code & \textbf{S1} MDCT, noise fill, rANS (4.02) & \textbf{S2} phase-invariant envelope (4.05) &  \\
Codex & \textbf{S1} sparse lapped transform (3.89) & \textbf{S4} sub-50 Hz removal (3.94) & \textbf{S7} noise in upper frequencies (4.01) \\
Qwen Code & \textbf{S1} 0--1 kHz waveform, noise above (2.43) &  &  \\
OpenCode & \textbf{S1} split band, LPC, bz2 (2.30) & \textbf{S3} noise shaping (2.34) & \textbf{S4} bz2 on side channel (2.35) \\
    \bottomrule
  \end{tabular*}
\end{table*}
 
\end{document}